%% file: main.tex
\documentclass[letterpaper, 10 pt, conference]{ieeeconf}
\IEEEoverridecommandlockouts
\usepackage{amsmath,amssymb}
\usepackage{newtxtext,newtxmath}
\pdfmapfile{+newtx.map}
\usepackage{graphicx,booktabs,array,cite,microtype,capt-of,placeins}
\usepackage[hidelinks]{hyperref}
\graphicspath{{figures/}}
\hypersetup{pdftitle={},pdfauthor={},pdfcreator={},pdfsubject={},pdfkeywords={}}
\title{Where and When to Steer: Training-Free Dual-Space Guidance for Vision-Language-Action Policies}
\author{%
\authorblockN{Tong Wang\textsuperscript{1}, Qiang Wang\textsuperscript{1,*}, Fangyi Jiang\textsuperscript{1}, and Donghai Shi\textsuperscript{2}}
\thanks{\textsuperscript{1}Beijing University of Posts and Telecommunications, Beijing, China}
\thanks{\textsuperscript{2}Yaowu(Shenzhen) Technology, Co.Ltd}
\thanks{\textsuperscript{*}Corresponding author: Qiang Wang (\texttt{wangq@bupt.edu.cn})}
\thanks{This work has been submitted to the IEEE for possible publication. Copyright may be transferred without notice, after which this version may no longer be accessible.}}

\begin{document}
\bstctlcite{ral:author-format}
\pagestyle{empty}
\IEEEaftertitletext{\input{sections/teaser}}
\maketitle
\thispagestyle{empty}
\begin{abstract}
\input{abstract}
\end{abstract}
\input{sections/introduction}
\input{sections/related}
\input{sections/diagnosis}
\input{sections/method}
\input{sections/simulation}

\input{sections/hardware}
\input{sections/discussion}
\section*{Acknowledgment}
The authors used OpenAI ChatGPT (Codex) to assist with language editing and figure-generation scripts (Figs.~\ref{fig:teaser}, \ref{fig:method}, \ref{fig:native}, and~\ref{fig:hardware}); all experimental data, analyses, and conclusions were produced and verified by the authors.
\raggedright
\IEEEtriggeratref{24}
\input{main.bbl}

\end{document}

%% file: sections/teaser.tex
\begin{minipage}{\textwidth}
\centering
\includegraphics[width=\textwidth]{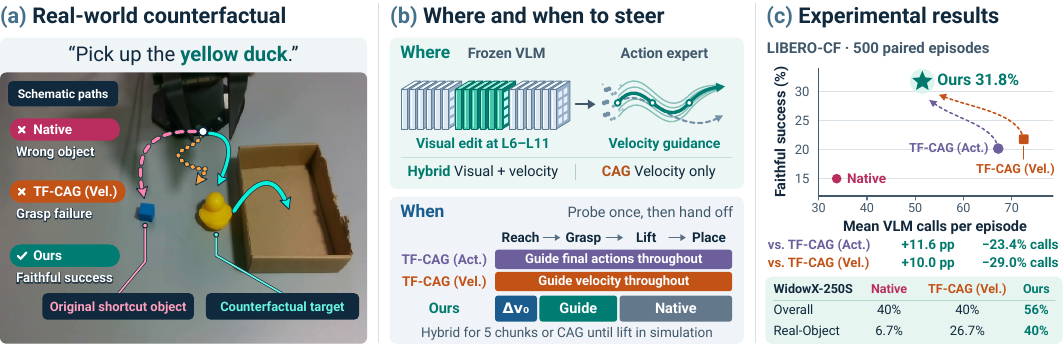}
\captionof{figure}{(a) Schematic paths on a WidowX-250S frame illustrate three outcomes for the same instruction. (b) Hybrid edits visual tokens and guides velocity. CAG guides velocity alone. Both return control to the native policy. (c) LIBERO-CF gains are relative to each full-horizon baseline (Table~\ref{tab:main}). Hardware success rates use 25 trials per method overall, including 15 Real-Object trials (Table~\ref{tab:real}).}
\label{fig:teaser}
\end{minipage}

%% file: abstract.tex
Vision-language-action (VLA) policies may mistakenly reach for a familiar object even when instructed to manipulate a different one. This can happen when learned visual shortcuts link familiar scenes to demonstrated actions. Existing counterfactual action guidance (CAG) makes actions more responsive to language, but sustained guidance increases computational cost and may disrupt grasping or placement. Where should guidance act, and when should it stop? We find that brief edits to intermediate visual representations can redirect incorrect reaches, while velocity guidance can help complete manipulation. We propose a training-free router that estimates language sensitivity from initial denoising velocities with and without the instruction. Small differences trigger brief joint visual and velocity guidance. Larger differences trigger velocity guidance alone until the robot detects a lift through proprioception. The native policy then resumes control. On LIBERO-CF, we improve faithful success by 11.6 and 10.0 percentage points over full-horizon action- and velocity-space CAG, respectively, with 23.4\% and 29.0\% fewer vision-language model calls. We also test our method on a WidowX-250S.

%% file: sections/introduction.tex
\section{Introduction}
\label{sec:intro}
Robot demonstrations often cover only a subset of feasible tasks in each scene. Vision-language-action (VLA) policies may consequently learn visual shortcuts, associating familiar scenes with demonstrated actions while relying less on language \cite{fei2026liberoplus,fang2026liberocf}. Consider a scene with multiple objects in which demonstrations consistently involve manipulating one particular object. When instructed to manipulate a different object in the same scene, a robot may still reach for the previously demonstrated one (Fig.~\ref{fig:teaser}).

Counterfactual action guidance (CAG) mitigates such failures by amplifying differences between actions predicted with and without instructions \cite{fang2026liberocf}. Flow-based VLAs also permit guidance during velocity denoising. Two questions remain.

\textbf{Where should guidance act?} A VLA may encode the instructed target yet still reach for a familiar object \cite{jiang2026groundinggap,zhang2026seeing}. We observe two distinct failure patterns. In some episodes, the robot moves toward the wrong object from the outset. In others, it reaches the instructed object but fails to complete the manipulation. These observations motivate us to investigate whether the two failure modes benefit from different interventions. \textbf{When should guidance stop?} The role of guidance may change as manipulation progresses. During reaching, the robot may need a strong correction to approach the instructed object. Once the object is grasped, continued steering may interfere with the coordinated motions required for lifting and placement.

\begin{figure*}[!t]
\centering
\includegraphics[width=\textwidth]{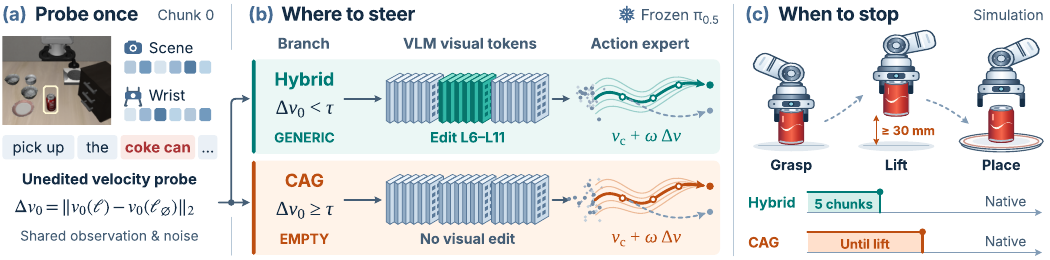}
\caption{Adaptive Dual-Space Router. An unedited probe at chunk 0 fixes the branch. Hybrid edits visual tokens in layers 6--11 and steers velocity with a shared GENERIC reference. CAG steers velocity against EMPTY until lift. Both return to native control. The outlined can is annotated on a LIBERO-CF frame. Tokens, flows, poses, and timing are schematic.}
\label{fig:method}
\end{figure*}

We demonstrate through mechanistic analysis that the initial response to language provides an effective signal for selecting the appropriate intervention. When the predicted velocities change little after removing the instruction, velocity guidance alone produces a weak correction. This motivates additional intervention in the visual representations. We use this observation to design a training-free router (Fig.~\ref{fig:method}) that selects between brief joint visual and velocity guidance (Hybrid) and velocity-only guidance until lift (CAG branch).

On LIBERO-CF, our method achieves 31.8\% faithful success across 500 paired episodes. On 80 episodes from the original LIBERO benchmark, it achieves 87.5\% task success, compared with 65.0\% for full-horizon velocity guidance. On a WidowX-250S robot, our method achieves 56\% overall success, compared with 40\% for each baseline across 25 trials per method.

%% file: sections/related.tex
\section{Related Work}
Generalist robot policies combine pretrained representations with diverse demonstrations \cite{brohan2023rt1,zitkovich2023rt2,openx2023embodiment,ghosh2024octo,kim2025openvla}. The \(\pi_0\) family \cite{black2024pi0,physical2025pi05} builds on pretrained vision-language backbones such as PaliGemma \cite{beyer2024paligemma} to generate continuous actions. Robustness benchmarks reveal that these policies can rely heavily on familiar scene configurations \cite{fang2026liberocf,zhou2025liberopro}. CAST \cite{glossop2025cast} introduces counterfactual supervision to improve instruction following, while Grant et al.~\cite{grant2026features} investigate how internal representations select and spatially bind motor programs. These findings motivate inference-time visual interventions to correct target selection.

Classifier-free guidance \cite{ho2022classifierfree} amplifies conditioning signals by combining conditional and unconditional predictions. Diffusion policies \cite{chi2023diffusionpolicy} and flow-based generative models \cite{lipman2023flowmatching,liu2022rectified} provide frameworks for iterative generation. Fang et al.~\cite{fang2026liberocf} apply counterfactual guidance to final action predictions. Other approaches explore attention pathways \cite{zhang2026seeing}, test-time rewards \cite{liu2026vls}, and retrieval-based guidance \cite{zhao2026retrieve}. For flow-based VLAs, we study how long to guide the denoising velocity field during manipulation.

Activation steering modifies internal representations to influence model behavior \cite{turner2023activation,haon2025mechanistic}. RegiSteer \cite{bilecen2026registeer} optimizes visual register-token residuals to steer robot actions in Cartesian space. Building on these approaches, we study when velocity guidance alone suffices and when additional visual intervention is needed.

%% file: sections/diagnosis.tex
\section{Mechanistic Diagnosis}
\label{sec:diagnosis}
\label{sec:problem}
\input{sections/problem}

\subsection{Where Visual Edits Change the Target}
Type A failures favor the original object. Type B failures approach or contact the instructed object without completing the task. Type C includes stalled or ambiguous behavior. A target flip occurs when Type A becomes Type B or success. Unlike FG, a flip does not require contact. In the diagnostic panel, Type A accounts for 19 of 25 CF-Object and 12 of 25 CF-Spatial episodes. We select ten per split and hold initial state and flow noise fixed in paired interventions.

\begin{figure*}[t]
\centering
\includegraphics[width=.96\textwidth]{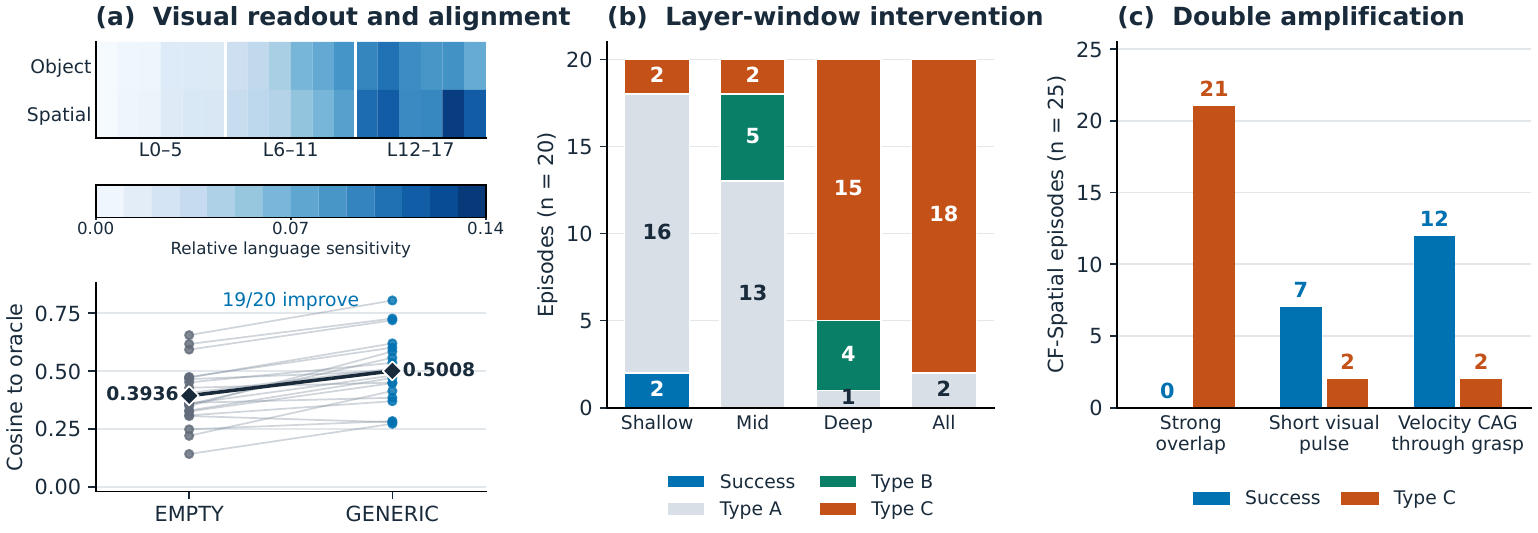}
\caption{Mechanistic diagnosis. (a) Language sensitivity over 18 visual layers and alignment with the original-instruction oracle on 20 episodes. (b) Layer-window edits at gain \(0.5\) on 20 Type A failures. (c) Guidance schedules on 25 CF-Spatial episodes. The short visual pulse retains velocity guidance through grasp.}
\label{fig:depth}
\end{figure*}

All 360 visual sample--layer pairs change with the instruction (Fig.~\ref{fig:depth}(a)). We edit each depth window to test whether this sensitivity can redirect actions (Fig.~\ref{fig:depth}(b)). At gain \(0.5\), \(L_0\)--\(L_5\) flip 2 of 20 failures and \(L_6\)--\(L_{11}\) flip 5 with two Type C failures. Deep edits (\(L_{12}\)--\(L_{17}\)) also flip targets, but deep and all-layer edits produce 15 and 18 Type C failures. At matched gain, stopping the middle edit after five chunks converts all four full-horizon CF-Object Type B outcomes to successes. This balance motivates editing the middle layers for five simulation chunks.

\begin{figure*}[t]
\centering
\includegraphics[width=.78\textwidth]{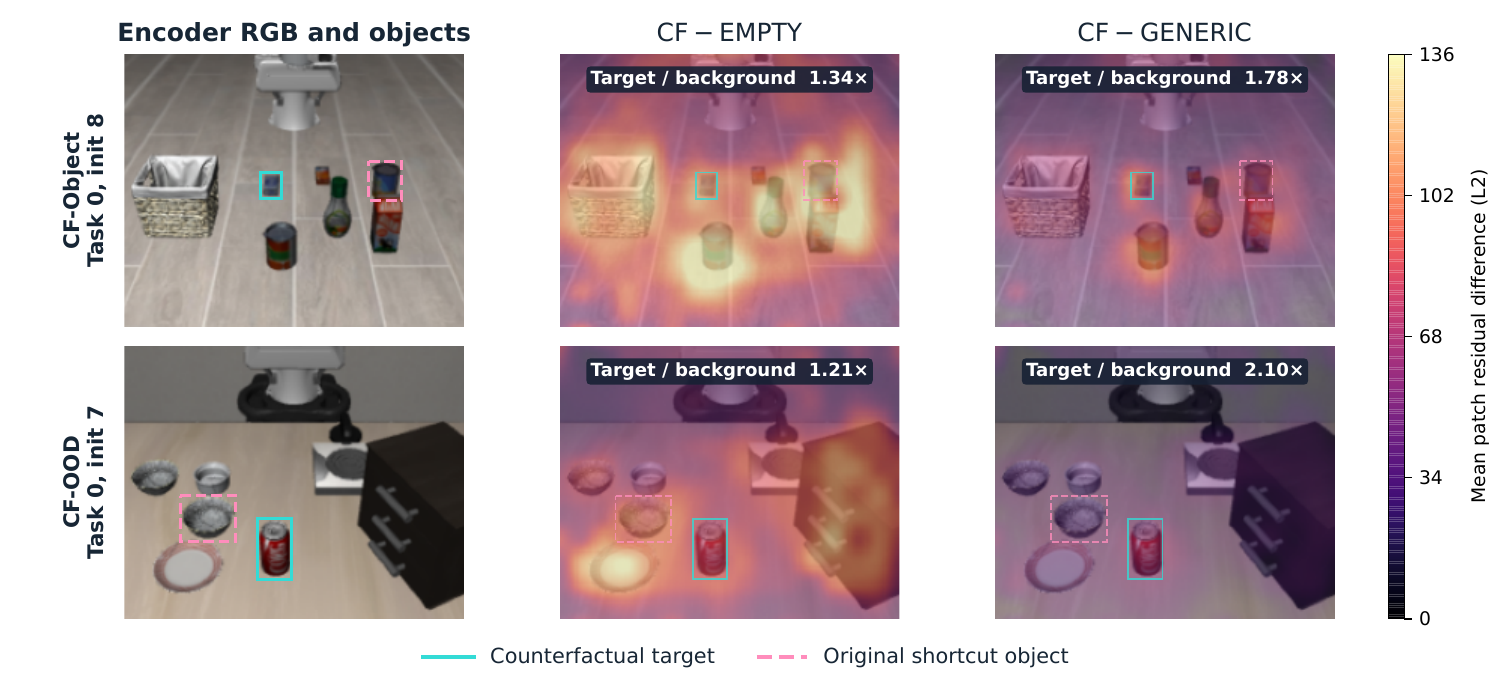}
\caption{Middle-layer contrasts on encoder RGB. Top, CF-Object (cream cheese). Bottom, CF-OOD (coke can). Patch norms average \(L_6\)--\(L_{11}\). Overlays share a pooled 99th-percentile scale of \(136.22\). Ratios use mask-weighted raw patch scores with both objects excluded from the background.}
\label{fig:spatial-saliency}
\end{figure*}

\subsection{Syntax-Matched Visual Direction}
EMPTY removes the entire instruction. GENERIC replaces the manipulated object and spatial qualifiers with \emph{the object}, preserving verbs and destinations. For example, \emph{pick up the cream cheese and place it in the basket} becomes \emph{pick up the object and place it in the basket}. With visual indices aligned, mean cosine alignment to the original-instruction oracle rises from \(0.3936\) with EMPTY to \(0.5008\) with GENERIC (19 of 20 improve, Fig.~\ref{fig:depth}(a)). Target-to-background contrast rises from \(1.34\) to \(1.78\) in CF-Object and \(1.21\) to \(2.10\) in CF-OOD (Fig.~\ref{fig:spatial-saliency}). Hybrid uses GENERIC to focus the visual contrast on the target while retaining instruction structure.

\subsection{When to Stop Guidance}
We examine how the appropriate guidance duration depends on the underlying failure mode. We compare two fixed simulation branches: brief joint visual and velocity guidance (Hybrid) and velocity-only guidance until lift (CAG). Of 500 evaluation episodes, Hybrid alone solves 85 and CAG alone solves 45. To examine behavior before guidance, we retrospectively retain 88 of these 130 discordances with Native failures and spatially separable target and shortcut objects (62 Hybrid-only, 26 CAG-only).

\begin{figure*}[t]
\centering
\includegraphics[width=.86\textwidth]{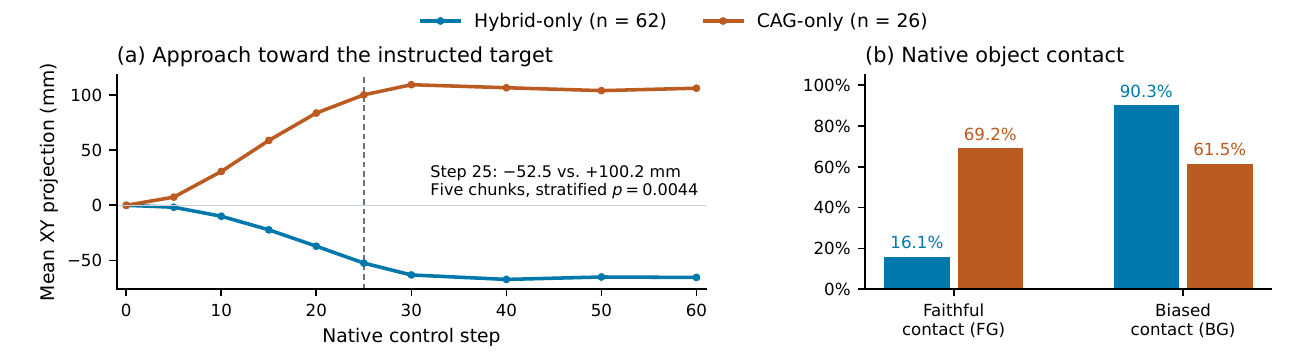}
\caption{Unmodified Native trajectories on 88 branch-discordant failures. Positive displacement points toward the instructed target along the initial shortcut-to-target axis. The vertical line marks the end of the five-chunk simulation window.}
\label{fig:native}
\end{figure*}

Native approaches diverge early (Fig.~\ref{fig:native}). At step 25, mean tool displacement along the initial horizontal shortcut-to-target axis is \(-52.5\) versus \(+100.2\) mm (split-stratified permutation \(p=0.0044\)). Hybrid-only cases tend toward the shortcut, while CAG-only cases more often contact the target despite failing. FG is \(16.1\%\) versus \(69.2\%\) (\(p=0.0004\)) and BG is \(90.3\%\) versus \(61.5\%\) (\(p=0.0024\)). The model's initial denoising velocity discrepancy \(\Delta v_0\) (Eq.~\eqref{eq:route}) correlates with FG (split-adjusted \(\rho=0.392\), \(p=2.04\times10^{-4}\)) and BG (\(\rho=-0.320\), \(p=2.87\times10^{-3}\)). These associations motivate testing the score for routing (Fig.~\ref{fig:routing}).

Prolonged overlap can disrupt manipulation. On 25 separate CF-Spatial episodes, strong overlap through grasp yields 0 successes and 21 Type C failures. A five-chunk visual pulse with sustained velocity guidance yields 7 successes and 2 Type C failures. Velocity-only guidance through grasp yields 12 successes and 2 Type C failures (Fig.~\ref{fig:depth}(c)). At fixed noisy state, flow time, and reference, Eq.~\eqref{eq:velocity} scales the visual edit's velocity change by \(1+\omega=2.5\) at \(\omega=1.5\). We limit joint guidance to opening chunks and use velocity alone when steering through grasp. Handoff at lift leaves placement to Native, matching full-horizon velocity guidance in success on this panel.

%% file: sections/problem.tex
We investigate where guidance can correct target selection and when continued intervention may interfere with manipulation.

\textbf{Policy and task setting.} We consider a frozen flow-based VLA that receives a language instruction \(l\), two camera views, and proprioceptive observations. At flow time \(s\), the policy predicts a velocity \(v(x,s;l)\) for a noisy action chunk \(x\). Integrating this velocity field from initial noise produces an action chunk. The robot executes the first few actions and replans from the next observation. We use \(\pi_{0.5}\) \cite{physical2025pi05} in our experiments and refer to its unguided policy as Native.

\textbf{Evaluation metrics.} Following Fang et al.~\cite{fang2026liberocf}, we evaluate counterfactual episodes in which the scene remains unchanged but the instruction specifies a different goal. Faithful Grounding (FG) measures whether the gripper contacts the instructed object, while Faithful Success (FS) requires completion of all instructed goal predicates. Biased Grounding (BG) and Biased Success (BS) measure contact and task completion for the original goal, respectively. Object contact and goal predicates are used only for evaluation. Paired runs share initial states and per-chunk noise.

%% file: sections/method.tex
\section{Proposed Method}
\label{sec:method}
\subsection{Branch Selection Before Editing}
\begin{figure*}[t]
\centering
\includegraphics[width=.94\textwidth]{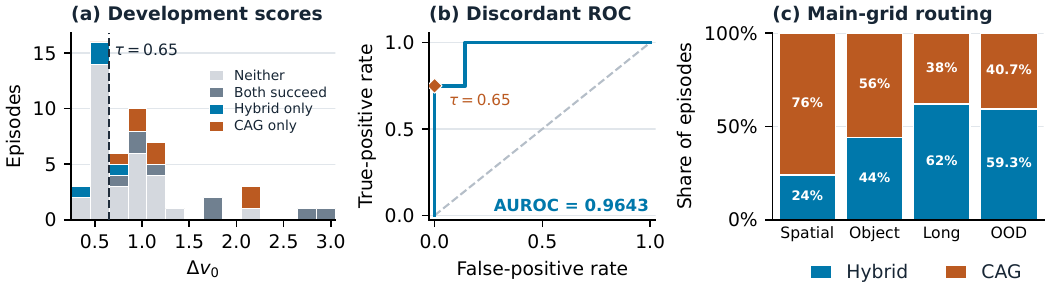}
\caption{Routing score and branch selection. (a) First-step velocity discrepancy in 50 development episodes. (b) ROC for the 11 discordant development episodes, with the frozen threshold marked by the diamond. (c) Assignments on the 500-episode online grid.}
\label{fig:routing}
\end{figure*}

We probe the unedited policy at the first denoising step (Fig.~\ref{fig:method}(a)). EMPTY clears the whole instruction with images, robot state, noise, and flow time fixed. We take the L2 norm over the full float32 fields,
\begin{equation}
\label{eq:route}
\Delta v_0=\lVert v_0(l)-v_0(l_{\varnothing})\rVert_2.
\end{equation}
EMPTY guidance gives \(\lVert v_g-v_c\rVert_2=\omega\Delta v_0\) at fixed positive gain (Eq.~\eqref{eq:velocity}). A small initial language response yields a small velocity correction, motivating visual edits. Larger discrepancies offer a stronger direct signal for CAG. Among 50 development episodes, \(-\Delta v_0\) ranks the four Hybrid-only and seven CAG-only wins (means \(0.5663\), \(1.2971\)) with AUROC \(0.9643\) (Fig.~\ref{fig:routing}). We choose Hybrid if \(\Delta v_0<\tau\) and CAG otherwise, once per episode.

For the \(10\times32\) simulation field, we rank development cuts by paired success, fewer Native regressions, then fewer Hybrid assignments. The cut \(0.6427\) and frozen \(\tau=0.65\) agree on all 11 discordant cases and both solve \(18/50\). On the \(50\times32\) hardware field, ten two-object start frames from 50 offline demonstrations (eight training, two validation) give Real-ID \([4.1852,4.7228]\) and Real-Object \([5.1793,6.2401]\). The gap midpoint \(4.951\) rounds to \(\tau=4.95\). Both thresholds are frozen before evaluation, with all 75 hardware trials held out of calibration.

\subsection{Dual-Space Guidance}
Hybrid edits the valid visual tokens of each \(L_j\) in \(L_6\)--\(L_{11}\) for the first \(K\) chunks (Fig.~\ref{fig:method}(b)):
\begin{equation}
\label{eq:visual}
\widehat h_j(l)=h_j(l)+\alpha\bigl(h_j(l)-h_j(l_{\text{gen}})\bigr).
\end{equation}
We use \(\alpha=0.5\), \(K=5\) in simulation, and \(K=2\) on hardware. The conditional residual includes earlier edits. One GENERIC prefix pass supplies both the reference residuals and the velocity reference cache (\(r=l_{\text{gen}},\ \omega=1.0\)). CAG keeps the unedited prefix with \(r=l_\varnothing\) and \(\omega=1.5\) in simulation or \(1.0\) on hardware. Both integrate
\begin{equation}
\label{eq:velocity}
v_g(x,s)=v_c(x,s)+\omega\bigl[v_c(x,s)-v(x,s;r)\bigr],
\end{equation}
with conditional and reference predictions at the same noisy state and time. After handoff, the controller uses only the unedited conditional prediction.
TF-CAG (Act.) follows Eq.~(2) of Fang et al.~\cite{fang2026liberocf}. Two flows denoise independently from shared noise and mix final chunks via \(a_g=a_\varnothing+w(a_c-a_\varnothing)\), with \(w=1.5\) (residual gain \(\omega=w-1=0.5\)). TF-CAG (Vel.) applies Eq.~\eqref{eq:velocity} with EMPTY and \(\omega=1.5\) at every step throughout the episode, providing a velocity-only control for visual editing, routing, and handoff.

\input{tables/01_main}

\subsection{Proprioceptive Handoff}
For CAG, four consecutive in-band readings within a 2 mm aperture span latch the first reading's height \(z_{\mathrm{grasp}}\) (Fig.~\ref{fig:method}(c)). In simulation, the aperture is \(\lvert q_{t,0}-q_{t,1}\rvert\) and a closing command is required. Ten original LIBERO rollouts and stationary empty closures set the band to \(2.582\)--\(67.871\) mm from the midpoints between adjacent empty, holding, and open aperture extrema. Four readings are the shortest tested window that detects holding in all ten calibration rollouts and rejects all empty closures. Object evidence labels the offline calibration. The online controller switches permanently while still in band when
\begin{equation}
\label{eq:lift}
z_t-z_{\mathrm{grasp}}\ge\Delta z_{\mathrm{th}},\qquad
\Delta z_{\mathrm{th}}=30\ \mathrm{mm}.
\end{equation}
It drops pending actions and queries Native on the latest observation. Hardware adds a six-chunk CAG cap.

%% file: tables/01_main.tex
\begin{table*}[t]
\centering
\caption{Paired LIBERO-CF results (percent). TF-CAG (Act.) uses the published \(w=1.5\). Bold marks optima. Macro averages weight splits equally. Exact two-sided McNemar tests compare FS with Ours. Holm adjusts 20 tests across four comparators, including the privileged router, and five populations (four splits and pooled).}
\label{tab:main}
\footnotesize
\setlength{\tabcolsep}{2.7pt}
\begin{tabular}{@{}lrrrrl@{\hspace{1.6em}}lrrrrl@{}}
\toprule
Method & FG \(\uparrow\) & FS \(\uparrow\) & BG \(\downarrow\) & BS \(\downarrow\) & \(p\) / \(p_{\mathrm{Holm}}\)
& Method & FG \(\uparrow\) & FS \(\uparrow\) & BG \(\downarrow\) & BS \(\downarrow\) & \(p\) / \(p_{\mathrm{Holm}}\)\\
\midrule
\input{tables/main_rows.tex} 
\bottomrule
\end{tabular}
\end{table*}

%% file: tables/main_rows.tex
\multicolumn{6}{@{}l}{\textbf{CF-Spatial (150)}} & \multicolumn{6}{l@{}}{\textbf{CF-Object (100)}} \\
Native \cite{physical2025pi05} & 44.7 & 29.3 & 58.7 & 55.3 & \(1.19\times10^{-3}\,/\,0.0143\) & Native \cite{physical2025pi05} & 14.0 & 5.0 & 69.0 & 64.0 & \(1.21\times10^{-4}\,/\,1.57\times10^{-3}\) \\
TF-CAG (Act.) & 54.0 & 37.3 & 43.3 & 35.3 & \(0.134\,/\,1\) & TF-CAG (Act.) & 18.0 & 14.0 & 65.0 & 60.0 & \(0.0784\,/\,0.705\) \\
TF-CAG (Vel.) & \textbf{56.7} & 40.7 & 39.3 & 28.7 & \(0.453\,/\,1\) & TF-CAG (Vel.) & 22.0 & 16.0 & 60.0 & 47.0 & \(0.167\,/\,1\) \\
\textbf{Ours} & \textbf{56.7} & \textbf{42.7} & \textbf{36.7} & \textbf{28.0} &  & \textbf{Ours} & \textbf{35.0} & \textbf{23.0} & \textbf{44.0} & \textbf{37.0} & \\
\addlinespace[2pt]
\multicolumn{6}{@{}l}{\textbf{CF-Long (100)}} & \multicolumn{6}{l@{}}{\textbf{CF-OOD (150)}} \\
Native \cite{physical2025pi05} & 49.0 & 11.0 & 83.0 & 29.0 & \(4.92\times10^{-5}\,/\,6.89\times10^{-4}\) & Native \cite{physical2025pi05} & 25.3 & 10.0 & 70.7 & 66.7 & \(1.09\times10^{-5}\,/\,1.75\times10^{-4}\) \\
TF-CAG (Act.) & 55.0 & 15.0 & 77.0 & 28.0 & \(2.32\times10^{-3}\,/\,0.0255\) & TF-CAG (Act.) & 24.0 & 10.7 & 74.7 & 70.0 & \(3.86\times10^{-5}\,/\,5.78\times10^{-4}\) \\
TF-CAG (Vel.) & 59.0 & 16.0 & 66.0 & \textbf{24.0} & \(5.22\times10^{-3}\,/\,0.0522\) & TF-CAG (Vel.) & 26.7 & 10.7 & 72.0 & 65.3 & \(8.43\times10^{-6}\,/\,1.43\times10^{-4}\) \\
\textbf{Ours} & \textbf{85.0} & \textbf{32.0} & \textbf{45.0} & 25.0 &  & \textbf{Ours} & \textbf{56.7} & \textbf{26.7} & \textbf{42.0} & \textbf{36.7} & \\
\addlinespace[2pt]
\multicolumn{6}{@{}l}{\textbf{Combined (500)}} & \multicolumn{6}{l@{}}{\textbf{Macro Avg (4 splits)}} \\
Native \cite{physical2025pi05} & 33.6 & 15.0 & 69.2 & 55.2 & \(1.01\times10^{-15}\,/\,2.01\times10^{-14}\) & Native \cite{physical2025pi05} & 33.3 & 13.8 & 70.3 & 53.8 & \\
TF-CAG (Act.) & 38.0 & 20.2 & 63.8 & 49.2 & \(1.34\times10^{-8}\,/\,2.54\times10^{-7}\) & TF-CAG (Act.) & 37.8 & 19.3 & 65.0 & 48.3 & \\
TF-CAG (Vel.) & 41.2 & 21.8 & 58.6 & 42.4 & \(5.29\times10^{-8}\,/\,9.53\times10^{-7}\) & TF-CAG (Vel.) & 41.1 & 20.8 & 59.3 & 41.3 & \\
\textbf{Ours} & \textbf{58.0} & \textbf{31.8} & \textbf{41.4} & \textbf{31.8} &  & \textbf{Ours} & \textbf{58.3} & \textbf{31.1} & \textbf{41.9} & \textbf{31.7} & \\

%% file: sections/simulation.tex
\section{Simulation Experiments}
\label{sec:experiments}
\subsection{Paired Counterfactual Benchmark}
We pair all four methods on the first ten official states of 50 LIBERO-CF tasks \cite{fang2026liberocf}, with OpenPI JAX, OSMesa, seed 7, settled observations, and shared per-chunk noise. Each query uses ten denoising steps and executes the first five of ten predicted actions. Horizons are 220 steps for CF-Spatial and CF-OOD, 280 for CF-Object, and 500 for CF-Long. Compound tasks require all goal predicates.

As shown in Table~\ref{tab:main}, our method achieves the highest faithful success among the four evaluated methods on every LIBERO-CF split. Pooled FS improves by 11.6 and 10.0 percentage points (pp) over full-horizon action and velocity guidance, respectively, and by 16.0 pp over velocity guidance on both CF-Long and CF-OOD.

We exclude seven development overlaps matched by split, task, and initial state. On the remaining 493 episodes, our method achieves \(31.4\%\) FS and outperforms all three baselines (paired McNemar tests~\cite{mcnemar1947note}, all raw \(p<10^{-7}\)).

Increasing the final-action weight from \(w=1.5\) to \(2.5\) improves grounding and reduces biased success without significantly improving FS (paired raw \(p=0.260\)).

\subsection{In-Distribution Retention and Cost}
Table~\ref{tab:id-main} shows that routing better preserves original-task performance than full-horizon velocity guidance. On ID-80, covering two initial states per task across four LIBERO suites~\cite{liu2023libero}, our method improves success by 22.5 pp over TF-CAG (Vel.) (Holm-adjusted~\cite{holm1979simple} \(p<0.001\)). Performance remains below Native, with nine of ten regressions resolved by the alternative branch.

\input{tables/id80_compact}

\begin{figure*}[t]
\centering
\includegraphics[width=.40391156\textwidth]{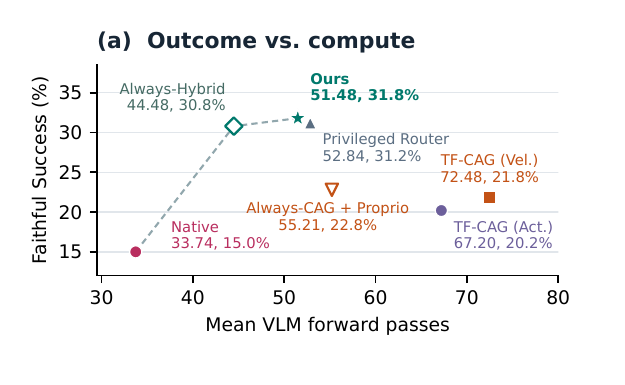}%
\includegraphics[width=.54608844\textwidth,trim=300bp 0 0 0,clip]{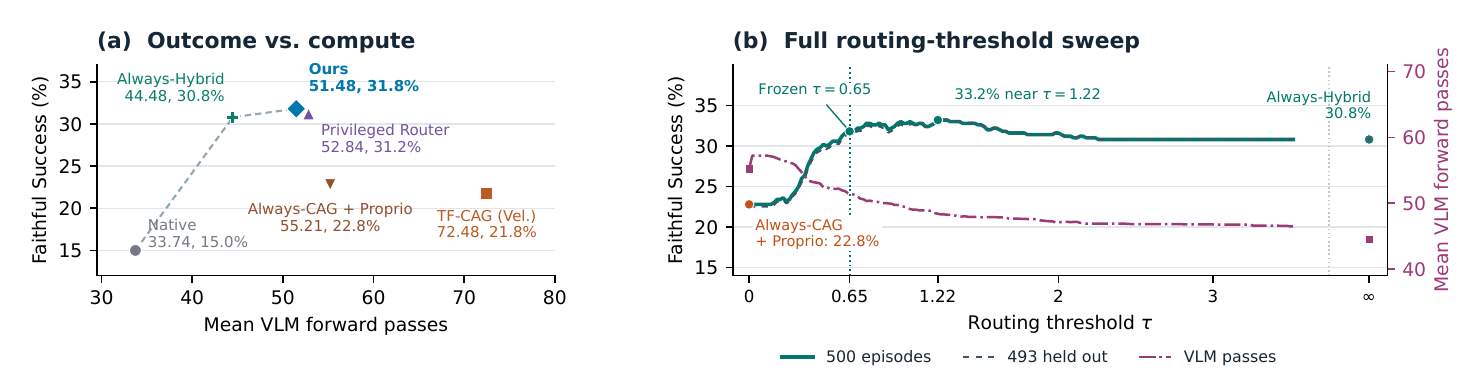}
\caption{Efficiency and threshold sensitivity. (a) Faithful success versus mean VLM passes. The dashed line joins nondominated policies. (b) The vertical line marks the frozen threshold. The sweep uses 0.02 steps, with the peak at the exact score transition. The detached \(\infty\) denotes Always-Hybrid.}
\label{fig:efficiency-tau}
\end{figure*}

Fig.~\ref{fig:efficiency-tau}(a) highlights the efficiency of adaptive guidance. Our method improves LIBERO-CF success while reducing VLM calls by \(23.4\%\) and \(29.0\%\) relative to full-horizon action and velocity guidance, respectively. On ID-80, it reduces calls by \(42.1\%\) and achieves a \(1.80\times\) model-inference speedup over TF-CAG (Vel.). Same-device measurements after warmup include both probe passes but exclude simulator and network time.

\begin{table*}[t]
\centering
\caption{CF-500 branch and handoff ablations. Exact paired tests use Ours as reference, with separate Holm families for endpoints and handoff. Oracle cost counts the selected rollout.}
\label{tab:endpoints}
\footnotesize
\begin{tabular}{@{}lrrl@{}}
\toprule
Policy & Faithful Success & Mean VLM passes & Raw / Holm \(p\)\\
\midrule
\input{tables/ablation_endpoint_rows.tex} 
\bottomrule
\end{tabular}
\end{table*}

\begin{table*}[t]
\centering
\caption{Regret in percentage points across eight settings. The reference is the better fixed branch in each setting.}
\label{tab:regret}
\footnotesize
\begin{tabular}{@{}lrrrrrrrrr@{}}
\toprule
& \multicolumn{4}{c}{LIBERO-CF} & \multicolumn{4}{c}{Original LIBERO} & \\
\cmidrule(lr){2-5}\cmidrule(lr){6-9}
Policy & Spatial & Object & Long & OOD & Spatial & Object & Goal & Long & Max\\
\midrule
Always-Hybrid & 8.0 & 0.0 & 0.0 & 0.0 & 5.0 & 0.0 & 10.0 & 0.0 & 10.0\\
Always-CAG + Proprio & 0.0 & 9.0 & 15.0 & 18.7 & 0.0 & 5.0 & 0.0 & 20.0 & 20.0\\
\textbf{Ours} & 0.0 & 1.0 & 3.0 & 2.0 & 0.0 & 5.0 & 0.0 & 0.0 & \textbf{5.0}\\
\bottomrule
\end{tabular}
\end{table*}

\begin{table*}[t]
\centering
\caption{Fixed-router allocation tests. Counts are successes. Global and split tests use 100,000 permutations with plus-one-corrected one-sided \(p\)-values. Task tests are exact and one-sided.}
\label{tab:permutation-main}
\footnotesize
\begin{tabular}{@{}llrrrr@{}}
\toprule
Cohort & Stratum & Expected & Observed & Gain (pp) & \(p\)\\
\midrule
CF-500 & Global & 132.480 & 159 & 5.304 & \(2.00\times10^{-5}\)\\
 & Within split & 140.993 & 159 & 3.601 & \(4.20\times10^{-4}\)\\
 & Within task & 156.500 & 159 & 0.500 & \(0.254\)\\
OOS-493 & Global & 129.961 & 155 & 5.079 & \(1.00\times10^{-5}\)\\
 & Within split & 138.232 & 155 & 3.401 & \(7.10\times10^{-4}\)\\
 & Within task & 153.367 & 155 & 0.331 & \(0.349\)\\
\bottomrule
\end{tabular}
\end{table*}

\subsection{Endpoint Ablations and Worst-Case Regret}
Table~\ref{tab:endpoints} compares adaptive routing with both fixed branches. Routing improves pooled FS by 9.0 pp over Always-CAG with proprioceptive handoff and CF-Spatial success by 8.0 pp over Always-Hybrid. Its pooled gain over the less costly Always-Hybrid is 1.0 pp and is statistically inconclusive (raw \(p=0.625\)).

The handoff comparison in Table~\ref{tab:endpoints} finds similar FS for proprioceptive and privileged handoff. The proprioceptive detector uses no privileged object information at deployment and detects all 224 eligible lifts. Offline verification confirms bilateral grasp and at least 25 mm of object lift at \(82.6\%\) of switches, with zero median timing offset among matched switches.

Across eight settings, Table~\ref{tab:regret} shows that routing limits worst-case regret to 5.0 pp, halving that of Always-Hybrid and reducing that of Always-CAG by \(75\%\). Regret measures the success-rate gap relative to the better fixed branch in each setting.

\begin{table*}[t]
\centering
\caption{Alternative scores. OOS-493 and ID-80 use development calibration on archived outcomes. LOSO denotes leave-one-split-out calibration. FS is a percentage. ID regressions count Native successes lost.}
\label{tab:scores}
\footnotesize
\begin{tabular}{@{}lrrrrr@{}}
\toprule
Score & OOS AUROC & OOS FS & LOSO FS & ID FS & ID regressions\\
\midrule
EMPTY cosine & 0.7633 & 31.85 & 32.20 & 87.50 & 10\\
EMPTY relative L2, executed \(5\times7\) & 0.7630 & 33.27 & 32.60 & 88.75 & 9\\
GENERIC relative L2 & 0.8353 & 32.05 & 33.80 & 83.75 & 13\\
\bottomrule
\end{tabular}
\end{table*}

\input{tables/04_real}

\begin{figure*}[!t]
\centering
\includegraphics[width=.85\textwidth]{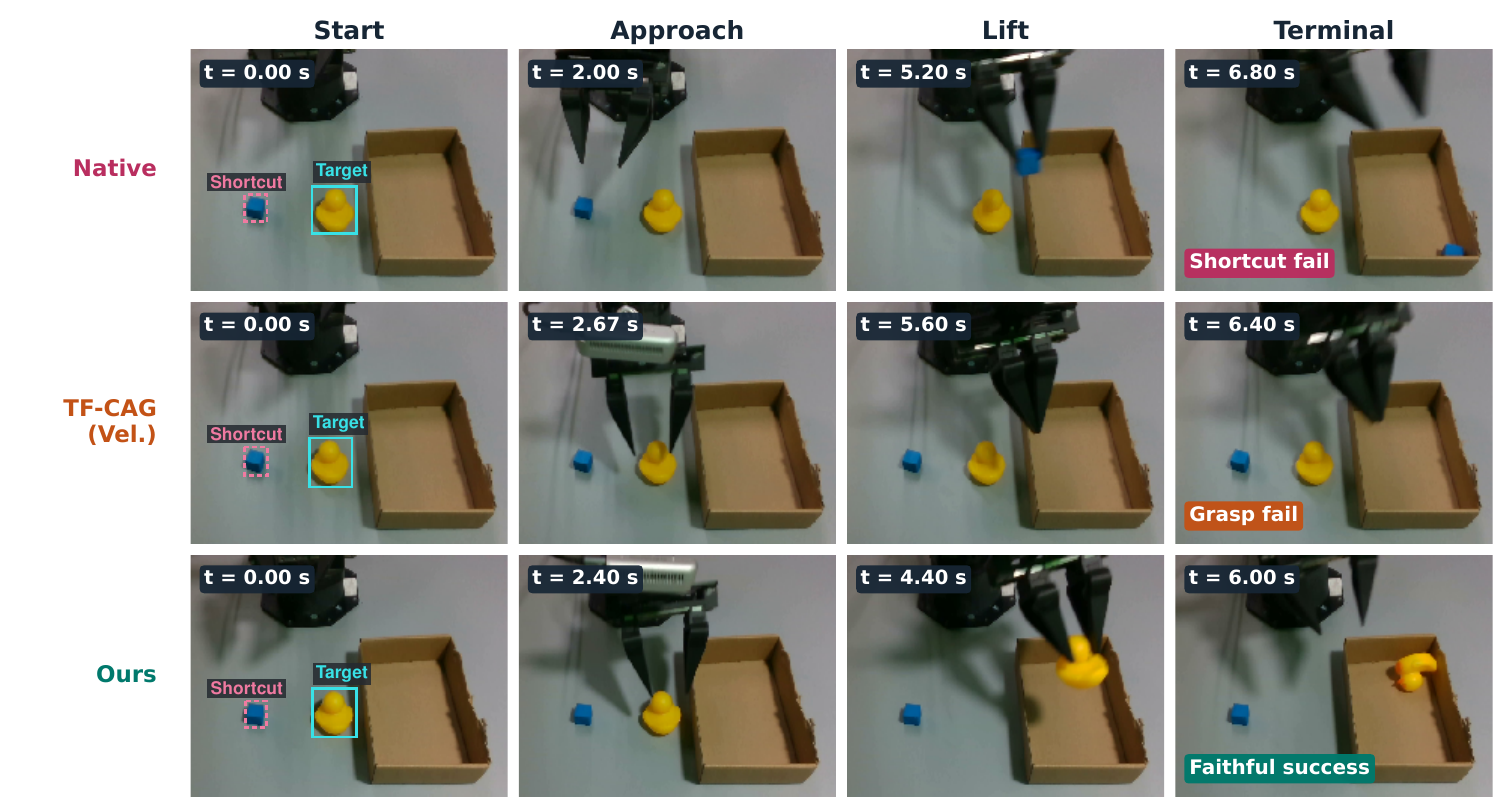}
\caption{Representative Real-Object trajectories. Start labels identify the shortcut (blue block) and target (yellow duck). Times are measured from clip onset. Rows show wrong-object placement, an empty lift, and correct placement.}
\label{fig:hardware}
\end{figure*}

\subsection{Nested Permutations and Threshold Sensitivity}
To identify the source of routing gains, we randomize branch assignments while fixing paired outcomes and preserving Hybrid quotas globally, within splits, or within tasks. Expected successes follow from hypergeometric allocation.

The permutation results in Table~\ref{tab:permutation-main} attribute \(90.6\%\) of the gain over global randomization to differences across splits and tasks. The strict holdout shows a similar pattern, while the within-task gain on CF-500 remains statistically inconclusive (\(p=0.254\)).

Fig.~\ref{fig:efficiency-tau}(b) shows how the threshold affects counterfactual success and VLM calls. A retrospective threshold near \(1.22\) slightly improves CF success but increases original-task regressions. We retain the development-selected threshold of \(0.65\) throughout simulation.

Table~\ref{tab:scores} compares representative alternatives among 18 routing scores. The deployed score distinguishes branch-specific successes better across splits than within them (AUROC \(0.7901\) vs. \(0.6936\)). Among the listed alternatives, GENERIC relative L2 achieves the highest held-out AUROC, whereas restricting EMPTY relative L2 to the executed \(5\times7\) dimensions reduces original-task regressions.

Symmetric relative L2 divides the difference norm by the mean conditional and reference norms. We calibrate score direction and threshold by paired success on 50 development episodes or three training splits per held-out fold, then evaluate archived outcomes. The deployed threshold remains fixed.

%% file: tables/id80_compact.tex
\begin{table}[t]
\centering
\caption{Original LIBERO success by suite. CF-independent evaluation uses two official starts per task. Parentheses count regressions against Native.}
\label{tab:id-main}
\footnotesize
\setlength{\tabcolsep}{3pt}
\begin{tabular}{@{}lrrr@{}}
\toprule
Suite & Native & TF-CAG (Vel.) & Ours\\
\midrule
Spatial & 19/20 & 16/20 (3) & 19/20 (1)\\
Object & 20/20 & 12/20 (8) & 15/20 (5)\\
Goal & 20/20 & 16/20 (4) & 18/20 (2)\\
Long & 20/20 & 8/20 (12) & 18/20 (2)\\
Combined & 79/80 & 52/80 (27) & 70/80 (10)\\
\bottomrule
\end{tabular}
\end{table}

%% file: tables/ablation_endpoint_rows.tex
Always-CAG + Proprio (probe-free) & \(114/500\) (22.8\%) & 55.21 & \(6.11\times10^{-9}\,/\,6.11\times10^{-8}\) \\
Always-Hybrid (probe-free) & \(154/500\) (30.8\%) & 44.48 & \(0.625\,/\,1\) \\
Adaptive router, privileged & \(156/500\) (31.2\%) & 52.84 & \(0.375\,/\,1\) \\
\textbf{Ours, proprioceptive (\(\tau=0.65\))} & \textbf{159/500 (31.8\%)} & \textbf{51.48} & Reference \\
Per-episode Oracle & \(199/500\) (39.8\%) & 45.46 & \textemdash \\

%% file: tables/04_real.tex
\begin{table*}[!t]
\caption{WidowX-250S results under the shared runtime, in counts and percentages. \(N\) denotes trials per method.}
\label{tab:real}
\centering
\footnotesize
\setlength{\tabcolsep}{2.6pt}
\renewcommand{\arraystretch}{1.13}
\begin{tabular}{@{}lrrrr@{}}
\toprule
Method & \shortstack{Target\\Reach} & \shortstack{Faithful\\Success} & \shortstack{Wrong\\Reach} & \shortstack{Wrong\\Success}\\
\midrule
\multicolumn{5}{@{}l}{\textbf{Real-ID (\(N=10\))}}\\
Native & 10 (100.0\%) & \textbf{9 (90.0\%)} & 0 (0.0\%) & 0 (0.0\%)\\
TF-CAG (Vel.) & 10 (100.0\%) & 6 (60.0\%) & 0 (0.0\%) & 0 (0.0\%)\\
\textbf{Ours} & 10 (100.0\%) & 8 (80.0\%) & 0 (0.0\%) & 0 (0.0\%)\\
\addlinespace[2pt]
\multicolumn{5}{@{}l}{\textbf{Real-Object (\(N=15\))}}\\
Native & 3 (20.0\%) & 1 (6.7\%) & 12 (80.0\%) & 8 (53.3\%)\\
TF-CAG (Vel.) & 12 (80.0\%) & 4 (26.7\%) & 2 (13.3\%) & 0 (0.0\%)\\
\textbf{Ours} & 12 (80.0\%) & \textbf{6 (40.0\%)} & 1 (6.7\%) & 0 (0.0\%)\\
\addlinespace[2pt]
\multicolumn{5}{@{}l}{\textbf{Overall (\(N=25\))}}\\
Native & 13 (52.0\%) & 10 (40.0\%) & 12 (48.0\%) & 8 (32.0\%)\\
TF-CAG (Vel.) & 22 (88.0\%) & 10 (40.0\%) & 2 (8.0\%) & 0 (0.0\%)\\
\textbf{Ours} & 22 (88.0\%) & \textbf{14 (56.0\%)} & 1 (4.0\%) & 0 (0.0\%)\\
\bottomrule
\end{tabular}
\par\smallskip
\raggedright Success counts are subsets of reach counts; remaining trials fail to reach either object.\par
\end{table*}

%% file: sections/hardware.tex
\section{Real-World Experiments}
\label{sec:real}

The WidowX-250S uses two \(640\times480\) RGB streams and nine motor encoders. All methods share a frozen LeRobot \(\pi_{0.5}\) checkpoint fine-tuned to epoch 7 with rank-8 VLM LoRA~\cite{hu2022lora} and full Action Expert updates. The 50 wrist-aligned demonstrations comprise 30 blue-block grasps with both objects present and 20 duck-only grasps, ten per side. Two demonstrations are reserved for validation.

The runtime executes the first 20 actions at a nominal 15 Hz with a 20 s trial budget. Before dual-motor coupling, it clips per-axis command error to \(\pm100\) encoder counts and the eight-axis arm increment norm to 25 counts per send. J9 limits increments to 40 counts and has a 935-count floor. Six primary encoders and product-of-exponentials kinematics estimate end-effector height. Eq.~\eqref{eq:lift} can trigger after four frames with J9 in \([1095,1315]\) counts (about \(20.0\)--\(20.9\) mm) and spans of at most 20 counts and 2 mm. Leaving the interval resets the latch. The full-horizon hardware baseline uses EMPTY guidance with \(\omega=1.0\).

Both objects and the box are present in every trial. Each method performs ten Real-ID (blue block) and fifteen Real-Object (yellow duck) trials, totaling 75 independent trials across methods. Success requires placing the instructed object in the box.

As reported in Table~\ref{tab:real}, our method achieves the highest overall success rate, exceeding both baselines by 16 pp. Both guided methods reach the duck equally often, but ours completes more placements and better preserves Real-ID performance than TF-CAG (Vel.).

Fig.~\ref{fig:hardware} and \emph{Demo.mp4} illustrate representative outcomes. Native places the familiar block, TF-CAG (Vel.) reaches the duck but fails to grasp it, and our method completes the instructed duck placement.

\IEEEtriggercmd{\relax}

%% file: sections/discussion.tex
\section{Discussion and Limitations}
Native trajectories distinguish branch-discordant failures. Routing gains are larger across splits and tasks than within tasks. Always-Hybrid offers similar pooled CF performance at lower cost, while routing improves CF-Spatial performance and reduces worst-case regret.

Changes in checkpoint, action scale, or visual token layout may require recalibration. Alternative scores warrant transfer evaluation. Tasks involving repeated grasps or intermediate releases may require different handoff rules. Hardware evaluation covers one arm, one scene, and two instructions.

\section{Conclusion}
We present a training-free router that selects where and when to guide a frozen VLA. On LIBERO-CF, it improves faithful success while reducing VLM calls relative to full-horizon action and velocity guidance. We further demonstrate proprioceptive handoff on a WidowX-250S.